\documentclass[wcp]{jmlr}

\usepackage{longtable}

\usepackage{booktabs}

\usepackage{lineno}
\usepackage{wrapfig}

\makeatletter
\let\Ginclude@graphics\@org@Ginclude@graphics 
\makeatother

\jmlrvolume{353,}
\jmlryear{2026}
\jmlrworkshop{ACML 2026}

\title[Selective Noise Detection for KG Quality Assurance]{QuERA: LLM-Augmented Selective Noise Detection for Cost-Aware Knowledge Graph Quality Assurance}

 \author{\Name{Haji Gul} \Email{23h1710@ubd.edu.bn}\\
  \Name{Piotr Koniusz} \Email{piotr.koniusz@unsw.edu.au}\\
   \addr School of Digital Science, Universiti Brunei Darussalam, Brunei Darussalam\\
\addr University of New South Wales, Sydney, Australia; CSIRO Data61}

\editors{Andy Song, Bo Han and Sarah Erfani}

\begin{document}

\makeatletter
\let \@jmlrpages \@empty
\renewcommand*{\@titlefoot}{\scriptsize\copyright\space\@jmlryear
  \space\@jmlr@authors.\hfill Accepted by ACML 2026.}
\makeatother

\maketitle

\begin{abstract}
Knowledge graphs (KGs) support many applications, such as question answering, recommendation systems, and retrieval-augmented generation. However, they often contain semantic noise, which refers to incorrect but seemingly reasonable facts (triples). Detecting these errors at scale is difficult because manual verification requires significant time. Although tri-embedding ensembles such as TREND (Tri-embedding Noise Detection) improve automated detection, they have various limitations: (i) they rely only on structural embedding signals and overlook the world knowledge captured by large language models (LLMs); (ii) they produce uncalibrated scores and cannot express uncertainty; and (iii) they require manual review of all flagged triples, keeping review costs proportional to the number of flagged triples.
This study introduces QuERA, a neuro-symbolic detector that combines LLMs with KG reasoning. QuERA (a) combines KG embeddings with a retrieval-augmented LLM-based evidence verifier, (b) estimates the probability of noise and the level of uncertainty using a deep ensemble, and (c) uses a selective-routing strategy to forward only uncertain triples for further review. 
QuERA is evaluated on FB13 and WN11 using 10\%, 20\%, and 40\% injected semantic noise. It achieves an average detection accuracy of 90.7\%, outperforming TREND (87.1\%) and KG-BERT (86.4\%), with greater improvements at higher noise levels. It also reduces the Expected Reliability Error from 8.7\% to 2.3\%, nearly halves the Area Under the Risk-Coverage Curve (AURC) from 0.062 to 0.030 compared with a confidence-based approach, and reduces the number of triples requiring review by 60–68\% while maintaining high KG accuracy after review. QuERA thus advances cost-aware, trustworthy KG quality assurance and operationalizes the LLM-based validation direction that prior work identified as future research.
\end{abstract}

\begin{keywords}
Knowledge Graphs, Noise Detection, Large Language Models, Reliability Estimation, Selective Prediction, Data Quality, Cost-Aware Learning.
\end{keywords}

\section{Introduction}
\label{sec:intro}
Knowledge graphs (KGs) represent knowledge as triples $(h,r,t)$ linking a head entity $h$ and tail entity $t$ through a relation $r$. They power semantic search, question answering, recommendation, and increasingly serve as the factual backbone of retrieval-augmented LLM systems \citep{hogan2021kg,lewis2020rag}. Whether created manually or extracted automatically, KGs inevitably contain noise in the form of incorrect triples caused by errors in entity linking, relation interpretation, or information extraction. This noise affects downstream tasks, while removing it remains challenging because manually checking triples requires considerable time and effort, especially for KGs containing billions of statements \citep{paulheim2018howmuch}.

Noise is commonly split into structural noise (obvious type violations, e.g.\ \textit{(Barack Obama, nationality, Soccer)}) and semantic noise (plausible but wrong, e.g.\ \textit{(Barack Obama, nationality, Canadian)}). Semantic noise is the harder and more prevalent problem because detecting it requires world knowledge and contextual judgment. Tri-embedding ensembles such as TREND \citep{jia2019trend} combine three KG embedding (KGE) models with a multilayer perceptron and then route the flagged triples for further verification, achieving strong accuracy at lower cost than full manual inspection.

Despite progress in KG noise detection \citep{xie2018confidence,chen2020nell,jia2019trend}, three issues remain open. \emph{First}, KGE signals, including text-enhanced ones, are learned from the graph itself and lack the broad world knowledge that modern LLMs encode. Retrieval-augmented LLM verification substantially improves fact checking \citep{lewis2020rag}, yet it has not been integrated into cost-aware KG noise detection. \emph{Second}, existing detectors output uncalibrated scores: a flag at probability $0.51$ is treated identically to one at $0.99$, so the system cannot quantify how confident it is, which is exactly the information a review pipeline needs. \emph{Third}, and most consequential for cost, prior pipelines forward \emph{all} flagged triples for review, so review effort grows linearly with the number of flags and with the noise level. The base tri-embedding work \citep{jia2019trend} itself named LLM-based triple validation as the key future direction. This study addresses these gaps with QuERA and makes the following contributions:

\begin{itemize}
\item \textbf{Evidence-Retrieval Arbitration (ERA):} To inject the world knowledge that structural embeddings lack, this study integrates a retrieval-augmented LLM verifier that scores each triple against retrieved natural-language evidence, and fuses this world-knowledge signal with complementary KGEs (KG-BERT, DistMult-HRS, TransD).
\item \textbf{Reliability Estimation (RE):} This study replaces a single MLP with a deep ensemble to improve trust score reliability. The ensemble mean provides a noise probability, while disagreement among its members estimates uncertainty. Reliability scaling further improves confidence calibration, reducing the Expected Reliability Error from 8.7\% to 2.3\%.
\item \textbf{Selective Routing:} To reduce review effort, this study sends only the most uncertain triples to experts for further review. This reduces the number of triples requiring review by 60--68\% while maintaining the same post-review KG quality.
\end{itemize}

\section{Related Work}
\label{sec:related}
\textit{Knowledge Graph Embeddings:} KGE models map entities and relations into a continuous space so that plausible triples score higher than implausible ones. Translational models such as TransE \citep{bordes2013transe}, TransH \citep{wang2014transh}, TransR \citep{lin2015transr}, and TransD \citep{ji2015transd} treat a relation as a (possibly projected) translation $h + r \approx t$; semantic-matching models such as DistMult \citep{yang2015distmult} and its hierarchical variant DistMult-HRS \citep{zhang2018hrs} use multiplicative interactions; and text-enhanced models such as AATE \citep{an2018aate} and KG-BERT \citep{yao2019kgbert} encode the surface forms of entities and relations with a pretrained language model, while convolutional \citep{nguyen2018convkb} and generative \citep{xiao2016transg} scorers offer further alternatives. Each embedding captures only part of the relational structure \citep{wang2017survey,dai2020survey}, motivating the use of KG-BERT, DistMult-HRS, and TransD encoders to capture different aspects of KG relationships.

\textit{Noise Detection and KG Quality:} Research in this area follows two directions. Embedding-based detectors \citep{xie2018confidence,chen2020nell} lose accuracy rapidly as noise rises because the embeddings are themselves corrupted during training. Manual evaluation frameworks \citep{paulheim2017refine,gao2019eval,qi2022eval} estimate KG accuracy through expert annotation and cluster sampling, but they are labor-intensive and do not localize individual noisy triples. The tri-embedding approach \citep{jia2019trend} combines automated detection with expert review of all flagged triples, whereas QuERA sends only selected triples for review.

\textit{LLMs for Fact Verification:} LLM-based verification often combines retrieved evidence with supported or refuted judgments for open-domain claims \citep{lewis2020rag}. However, LLM predictions can be noisy and poorly calibrated \citep{guo2017calibration}, and checking every triple with an LLM is costly. Therefore, QuERA uses the LLM as one source of evidence rather than relying on it alone. Previous studies \citep{dong2025refining,dong2026semantic} use LLM verdicts alone or combine them with rule-based signals to detect noise. In contrast, QuERA treats the LLM verdict as one calibrated feature, estimates uncertainty from the available evidence, and uses it to decide which triples require further review.

\textit{Reliability Estimation and Selective Prediction:} Deep ensembles estimate prediction uncertainty \citep{lakshminarayanan2017ensembles}, temperature scaling improves calibration \citep{guo2017calibration}, and the reject option allows uncertain predictions to be set aside \citep{elyaniv2010selective,geifman2017selectivenet}, with performance evaluated using the Area Under the Risk-Coverage Curve (AURC). QuERA's ambiguity score combines predictive entropy (used in uncertainty sampling) with ensemble disagreement (used in query-by-committee), which makes the routing process similar to a single-round, budgeted active-learning step. To the best of current knowledge, QuERA is the first approach to combine reliability-based trust scoring with selective routing under a review budget for cost-aware KG noise detection, turning uncertain predictions into targeted review decisions.

\section{Methodology}
\label{sec:method}
\begin{figure}[t]
 \vspace{-0.4cm}
  \centering
  \includegraphics[width=\textwidth]{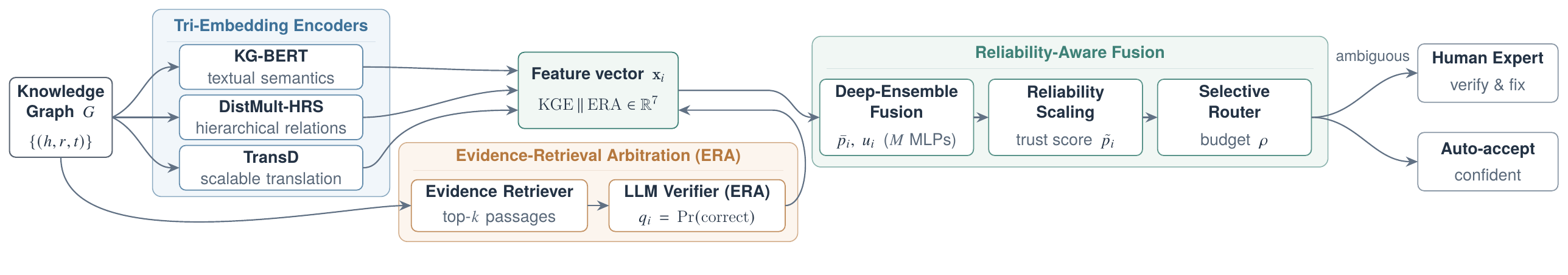}
  \vspace{-0.8cm}
\caption{QuERA architecture: KGE encoders and an LLM verifier extract triple features, a deep ensemble estimates trust and uncertainty, and a selective router identifies triples for further review.}
  \label{fig:arch}
  \vspace{-0.4cm}
\end{figure}

KG is a set of triples $G=\{\tau_1,\dots,\tau_n\}$ with $\tau_i=(h_i,r_i,t_i)$. A noisy triple carries an error in its head or tail, $(h',r,t)$ or $(h,r,t')$. This study aims to develop a detector that assigns each triple a trust score $\tilde p_i \in [0,1]$, representing the probability that $\tau_i$ is noisy, along with an evidence spread $u_i \ge 0$, and then selects a limited set of triples for further review. 
Figure \ref{fig:arch} illustrates the QuERA architecture. Three KGE encoders and an LLM-based evidence verifier generate features for each triple. A deep-ensemble fusion head estimates the noise probability and evidence spread $(\bar p_i, u_i)$. Temperature scaling improves probability calibration, while a selective router divides triples into automatically processed and further-reviewed sets.

\textbf{Base Embedding Signals:}
Three encoders are used to capture different aspects of relational structure. For each triple $\tau_i$, encoder $E_m$ produces a plausibility score $s_m(\tau_i)\in\mathbb{R}$, where a higher score indicates greater plausibility:
\begin{align}
s_{\text{KG-BERT}}(\tau_i) &= \mathbf{w}^{\top}\mathbf{c}_i, \qquad
\mathbf{c}_i = \text{BERT}_{\texttt{[CLS]}}\big(\texttt{[CLS]}\ h_i\ \texttt{[SEP]}\ r_i\ \texttt{[SEP]}\ t_i\ \texttt{[SEP]}\big), \\
s_{\text{DistMult-HRS}}(\tau_i) &= \langle \mathbf{h}_i,\ \mathbf{r}_i,\ \mathbf{t}_i\rangle
 = \sum_{d} h_{i,d}\, r_{i,d}\, t_{i,d}, \qquad
 \mathbf{r}_i = \mathbf{r}^{\text{c}}_i + \mathbf{r}^{\text{rel}}_i + \mathbf{r}^{\text{s}}_i, \\
s_{\text{TransD}}(\tau_i) &= -\big\| \mathbf{h}_{i\perp} + \mathbf{r}_i - \mathbf{t}_{i\perp} \big\|_2 .
\end{align}

\begin{wrapfigure}{r}{0.48\textwidth}
\vspace{-10pt}
\centering
\includegraphics[width=\linewidth]{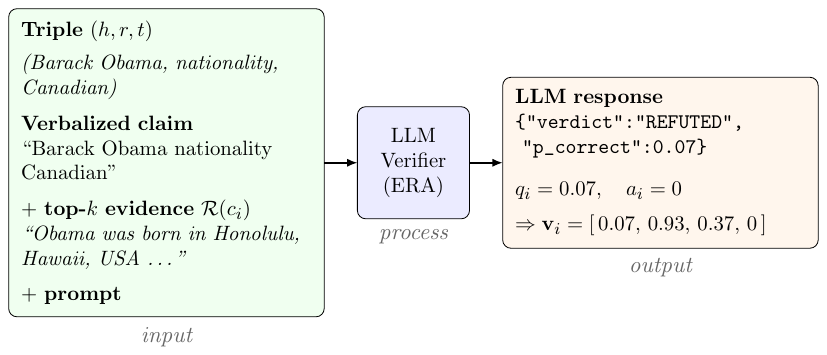}
\caption{The ERA verifier: the LLM scores a verbalized triple against retrieved evidence, yielding the soft feature $\mathbf{v}_i$.}
\label{fig:era_flow}
\vspace{-10pt}
\end{wrapfigure}
Here $\mathbf{c}_i$ is the final \texttt{[CLS]} representation of the textual triple and $\mathbf{w}$ the KG-BERT classification weights \citep{yao2019kgbert}; in DistMult-HRS the relation embedding sums cluster-, relation-, and sub-relation-level components \citep{zhang2018hrs}; and $\mathbf{h}_{i\perp},\mathbf{t}_{i\perp}$ denote the dynamic head and tail projections of TransD \citep{ji2015transd}. Boldface denotes vectors, with $\mathbf{h}_i,\mathbf{r}_i,\mathbf{t}_i\in\mathbb{R}^d$ the head, relation, and tail embeddings. Each score is standardized to zero mean and unit variance, $\hat s_m = (s_m-\mu_m)/\sigma_m$, before fusion so that no single encoder dominates the fused feature by scale alone.

\textbf{Evidence-Retrieval Arbitration (ERA):}
The LLM verifier adds world knowledge that embedding scores cannot capture. For each triple $\tau_i$, the claim $c_i=\text{verbalize}(h_i,r_i,t_i)$ is formed, the top-$k$ evidence passages $\mathcal{R}(c_i)$ are retrieved, and an LLM estimates the probability that the claim is {correct}:
\begin{equation}
q_i \;=\; \Pr\nolimits_{\text{LLM}}\big(\text{correct}\mid c_i, \mathcal{R}(c_i)\big) \in [0,1].
\end{equation}
The verifier may also abstain (not enough information), giving a binary flag $a_i\in\{0,1\}$. As Figure \ref{fig:era_flow} summarize ERA as a four-dimensional feature
\begin{equation}
\mathbf{v}_i \;=\; \big[\, q_i,\ 1-q_i,\ H_b(q_i),\ a_i \,\big],
\qquad
H_b(q) = -q\log_2 q - (1-q)\log_2(1-q),
\end{equation}
where $H_b$ is the binary entropy (with $0\log_2 0 := 0$), capturing the verifier's own uncertainty. Because LLM verdicts are themselves noisy and miscalibrated \citep{guo2017calibration}, three design choices contain their errors: (i) the verdict enters as the soft feature $\mathbf{v}_i$, not as a label; (ii) $H_b(q_i)$ and $a_i$ let the fusion head down-weight low-confidence verdicts; and (iii) disagreement between $\mathbf{v}_i$ and the embedding scores increases the evidence spread $u_i$ and ambiguity $\alpha_i$, routing such triples for further review.

\textbf{Deep-Ensemble Fusion and Reliability Estimation (RE):}
The per-triple feature vector concatenates the standardized embedding scores with the ERA features,
\begin{equation}
\mathbf{x}_i \;=\; \big[\, \hat s_{\text{KG-BERT}}(\tau_i),\ \hat s_{\text{DistMult-HRS}}(\tau_i),\
\hat s_{\text{TransD}}(\tau_i)\ \big\Vert\ \mathbf{v}_i \,\big] \in \mathbb{R}^{7}.
\end{equation}
An ensemble of $M$ MLP classifiers $\{g_{\theta_m}\}_{m=1}^{M}$ is trained \citep{lakshminarayanan2017ensembles}. Each classifier uses a bootstrap sample, independent initialization, and dropout, where $g_{\theta_m}(\mathbf{x}_i)=\sigma(\text{MLP}_{\theta_m}(\mathbf{x}_i))$ estimates $\Pr(\text{noise}\mid \mathbf{x}_i)$. The ensemble provides both a predictive probability through its mean and an evidence-spread estimate through disagreement among its members, which a single MLP cannot capture and the router later uses:

\begin{equation}
\bar p_i \;=\; \frac{1}{M}\sum_{m=1}^{M} g_{\theta_m}(\mathbf{x}_i), \qquad
u_i \;=\; \frac{1}{M}\sum_{m=1}^{M}\big(g_{\theta_m}(\mathbf{x}_i)-\bar p_i\big)^2 .
\end{equation}
Each member minimizes the binary cross-entropy
$\mathcal{L}(\theta_m)= -\frac{1}{|B|}\sum_{i\in B} \big[y_i\log g_{\theta_m}(\mathbf{x}_i) + (1-y_i)\log\big(1-g_{\theta_m}(\mathbf{x}_i)\big)\big]$ over mini-batches $B$, with $y_i=1$ for noisy triples.

\textbf{Reliability Scaling:}
Ensemble means are sharper but not necessarily reliable as probabilities. Following \citep{guo2017calibration}, we learn a single temperature $T>0$ on a held-out validation split by minimizing the negative log-likelihood of the temperature-scaled logit:
\begin{equation}
\tilde p_i \;=\; \sigma\!\Big(\tfrac{1}{T}\,\sigma^{-1}(\bar p_i)\Big), \qquad
T^\star = \arg\min_{T>0}\ -\!\!\sum_{i\in \text{val}}\! \big[y_i\log \tilde p_i + (1-y_i)\log(1-\tilde p_i)\big].
\end{equation}
Reliability is measured using the Expected Reliability Error (ERE), defined as the binned Expected Calibration Error of \citep{guo2017calibration} over $K$ confidence bins $\{B_k\}$:
\begin{equation}
\text{ERE} \;=\; \sum_{k=1}^{K} \frac{|B_k|}{n}\,
\big|\,\text{acc}(B_k) - \text{conf}(B_k)\,\big|,
\end{equation}
where $\text{conf}(B_k)$ is the mean confidence $\max(\tilde p_i, 1-\tilde p_i)$ of the triples in bin $B_k$ and $\text{acc}(B_k)$ is the fraction of them whose thresholded prediction is correct. Because binned calibration error is sensitive to the number and placement of bins \citep{nixon2019ace,roelofs2022mitigating}, $K$ is fixed across all methods for a fair comparison.

\textbf{Budget-Aware Selective Routing:}
Given trust scores and evidence-spread estimates, we define a per-triple \emph{ambiguity} score
\begin{equation}
\alpha_i \;=\; H_b(\tilde p_i) \;+\; \lambda \sqrt{u_i},
\label{eq:amb}
\end{equation}
which is large when the reliability-scaled prediction lies near the decision boundary or when ensemble members disagree. Let $\rho\in[0,1]$ be the review budget, expressed as a fraction of the $n$ triples. The router sends the $\lceil \rho n\rceil$ triples with the highest $\alpha_i$ for expert review and auto-decides the rest by thresholding $\tilde p_i$ at $0.5$:

\begin{equation}
\text{route}(\tau_i) =
\begin{cases}
\text{human}, & \alpha_i \ge \eta_\rho,\\[2pt]
\text{auto}: \ \hat y_i = \mathbf{1}[\tilde p_i \ge 0.5], & \text{otherwise},
\end{cases}
\qquad
\eta_\rho = \text{quantile}_{1-\rho}\big(\{\alpha_i\}_{i=1}^{n}\big).
\end{equation}
A risk-constrained variant \citep{elyaniv2010selective,geifman2017selectivenet} instead sorts triples by increasing $\alpha_i$ and auto-accepts the largest prefix $S_c$ (the $c$ least ambiguous triples) whose \emph{selective risk}, the error rate among auto-accepted triples, stays below a target $\epsilon$:
\begin{equation}
\max_{c\in\{1,\dots,n\}}\ c \quad \text{s.t.}\quad
\frac{1}{c}\sum_{i\in S_c}\mathbf{1}[\hat y_i \ne y_i] \le \epsilon .
\end{equation}

\begin{wraptable}{r}{0.62\textwidth}
\vspace{-15pt}
\centering
\small
\caption{Statistics of the FB13 and WN11 benchmarks.}
\vspace{0.6cm}
\label{tab:datasets}
\begin{tabular}{lrrrrr}
\toprule
Dataset & Entities & Relations & Train & Valid & Test \\
\midrule
FB13 & 75{,}043 & 13 & 316{,}232 & 5{,}908 & 23{,}733 \\
WN11 & 38{,}696 & 11 & 112{,}581 & 2{,}609 & 10{,}544 \\
\bottomrule
\end{tabular}
\vspace{-10pt}
\end{wraptable}
Selective quality is summarized by the Area Under the Risk-Coverage curve, $\text{AURC}=\int_0^1 \text{risk}(c)\,dc$, where $\text{risk}(c)$ is the selective risk when the fraction $c$ of least-ambiguous triples is auto-accepted; lower is better.  

\section{Experiments and Results}
\label{sec:exp}
QuERA is evaluated on two standard triple classification benchmarks, FB13 and WN11 \citep{bordes2013transe} (Table~\ref{tab:datasets}), 
FB13 and WN11 (Table~\ref{tab:datasets})
which are also used by the base tri-embedding work \citep{jia2019trend}. Since neither dataset has noise labels, semantic noise is injected following prior KG noise-detection studies \citep{xie2018confidence,zhang2018hrs}. For a fraction of training triples, the head or tail is replaced with another entity that has appeared in the same position for that relation. This type-constrained corruption produces plausible but wrong triples, such as \textit{(Barack Obama, nationality, Canadian)}, rather than obvious type errors, such as \textit{(Barack Obama, nationality, Soccer)}. Such noise is harder to detect and closer to the errors made by real extraction systems. Noise is injected at three levels, $10\%$, $20\%$, and $40\%$, ranging from mild to high noise, where embedding-only detectors are known to degrade.

\begin{table}[h!]
\centering
\caption{Noise-detection accuracy (\%) on FB13 and WN11 at 10/20/40\% injected semantic noise. Best per column in \textbf{bold}.}
\label{tab:accuracy}
\resizebox{\textwidth}{!}{%
\begin{tabular}{lcccccccc|c}
\toprule
Method & FB13 & FB13-10 & FB13-20 & FB13-40 & WN11 & WN11-10 & WN11-20 & WN11-40 & AVG \\
\midrule
TransE & 81.1 & 78.2 & 76.1 & 73.3 & 74.9 & 71.7 & 68.4 & 64.7 & 73.5 \\
TransH & 83.1 & 80.5 & 78.3 & 75.2 & 78.3 & 75.8 & 73.0 & 69.4 & 76.7 \\
TransR & 82.2 & 79.1 & 75.8 & 72.4 & 85.7 & 82.2 & 78.1 & 75.3 & 78.8 \\
TransD & 89.1 & 87.7 & 84.9 & 81.2 & 86.2 & 83.3 & 80.5 & 76.1 & 83.6 \\
TransG & 87.2 & 86.1 & 83.4 & 80.1 & 87.3 & 85.4 & 82.7 & 79.4 & 83.9 \\
DistMult-HRS & 88.9 & 87.6 & 84.2 & 78.3 & 88.8 & 85.1 & 81.9 & 79.2 & 84.2 \\
AATE & 87.1 & 85.3 & 82.6 & 77.9 & 87.6 & 85.3 & 82.8 & 78.8 & 83.4 \\
ConvKB & 87.6 & 84.9 & 81.3 & 78.6 & 86.2 & 84.0 & 84.2 & 81.5 & 83.5 \\
KG-BERT & 90.3 & 88.2 & 85.1 & 80.7 & 92.8 & 87.6 & 85.1 & 82.0 & 86.4 \\
TREND (base) & 88.6 & 88.3 & 85.4 & 82.7 & 91.1 & 89.0 & 87.3 & 84.5 & 87.1 \\
\midrule
QuERA (ours) & \textbf{91.8} & \textbf{91.2} & \textbf{89.7} & \textbf{87.4} & \textbf{93.6} & \textbf{92.1} & \textbf{90.8} & \textbf{88.9} & \textbf{90.7} \\
\bottomrule
\end{tabular}%
}
\end{table}

\begin{figure}[h!]
\centering
\includegraphics[width=0.90\textwidth]{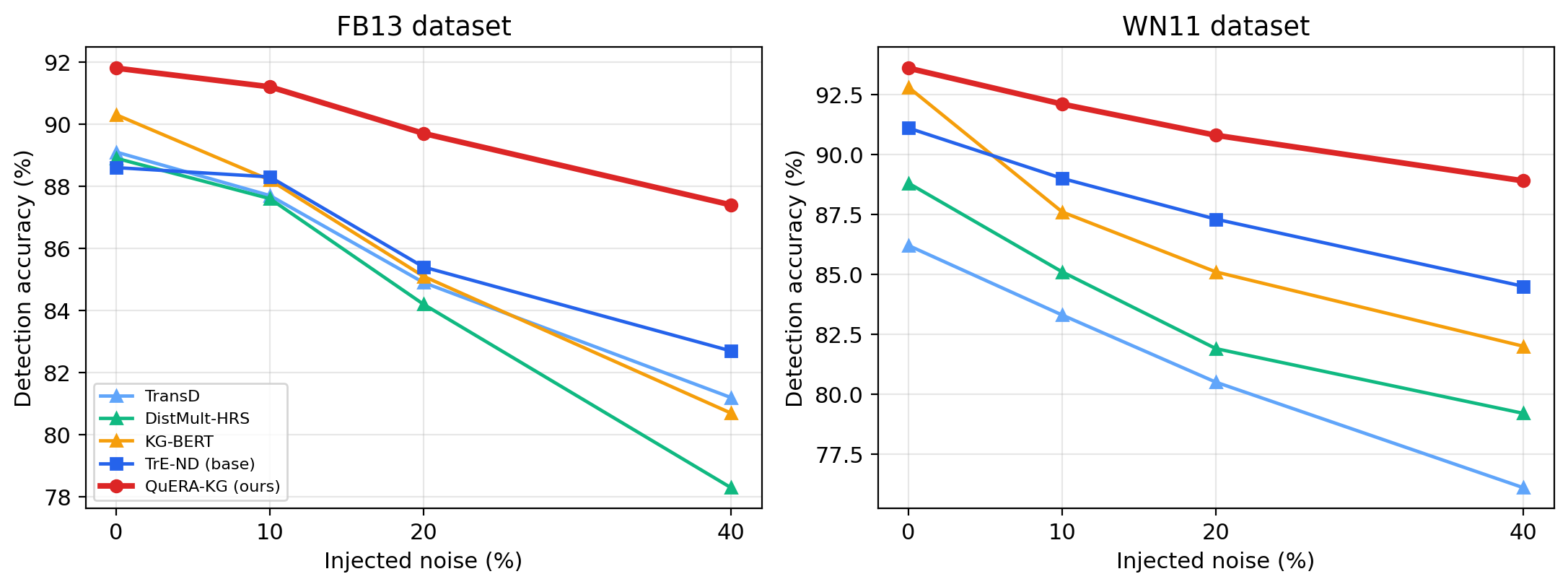}
\caption{Noise-detection accuracy versus injected noise.}
\label{fig:accuracy}
\end{figure}

\begin{figure}[h!]
\centering
\includegraphics[width=0.90\textwidth]{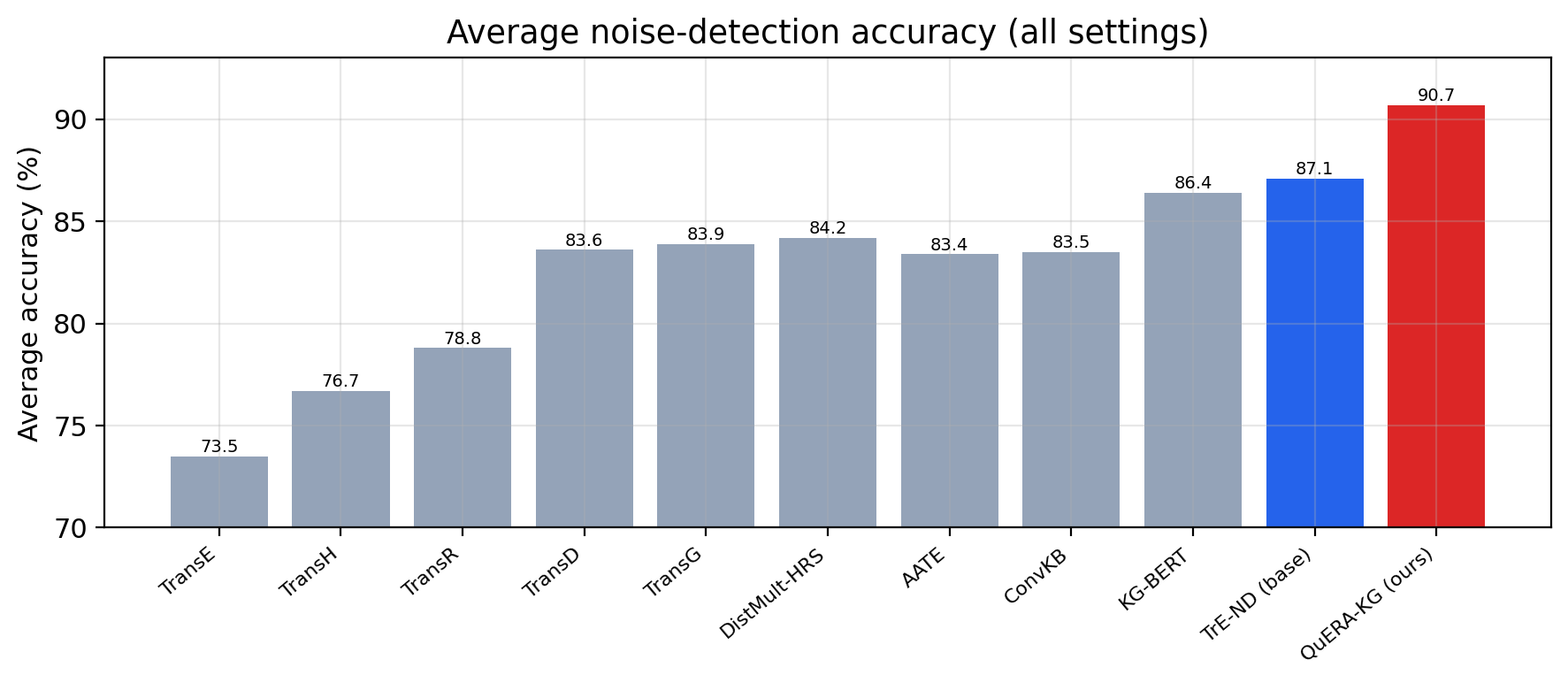}
\caption{Average accuracy across all eight settings.}
\label{fig:avgbar}
\end{figure}

\begin{figure}[h!]
\centering
\includegraphics[width=0.95\textwidth]{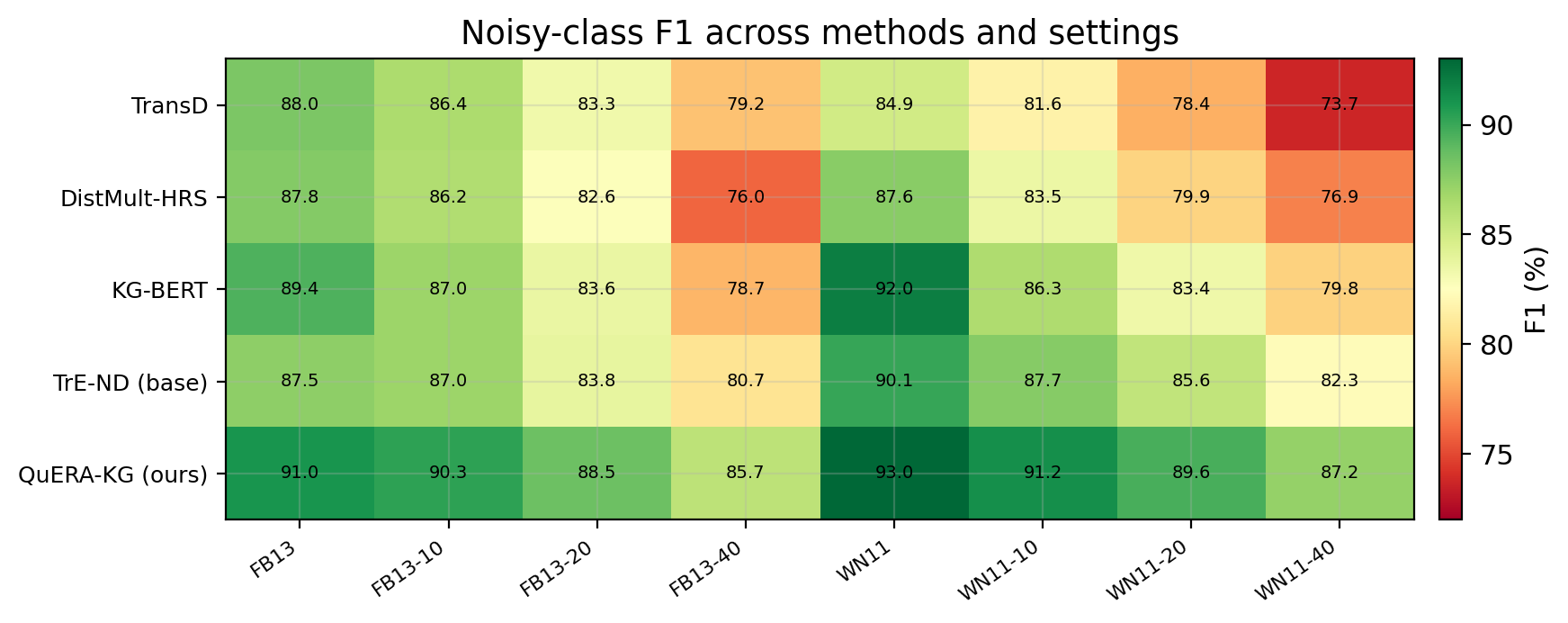}
\caption{Noisy-class $F_1$ (\%) across methods. QuERA is strongest, especially under high noise (FB13-40, WN11-40).}
\label{fig:f1heat}
\end{figure}

\begin{figure}[h!]
\centering
\includegraphics[width=0.90\textwidth]{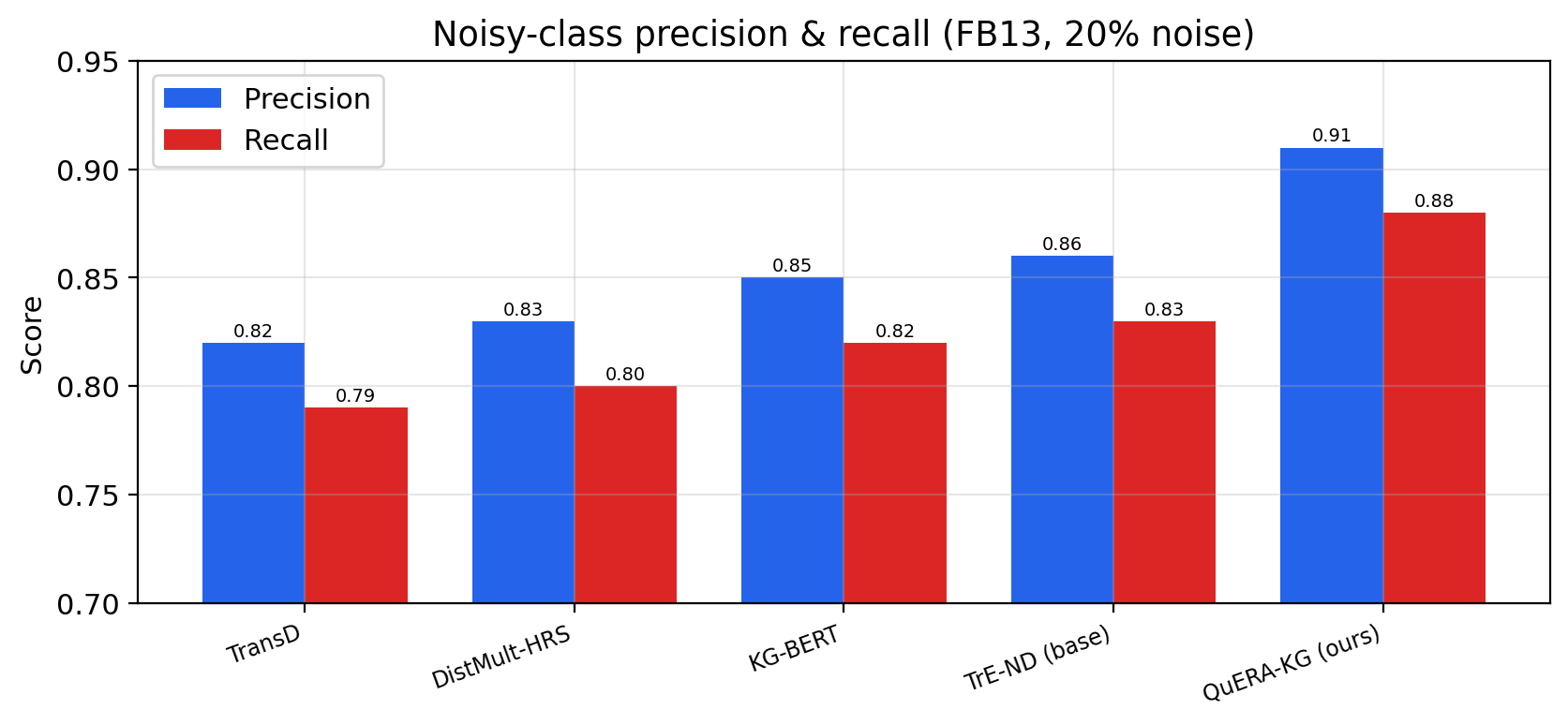}
\caption{Noisy-class precision and recall, QuERA improves both simultaneously, indicating fewer false alarms \emph{and} fewer missed errors.}
\label{fig:precrec}
\end{figure}

\textbf{Noise-Detection Accuracy:}
Table~\ref{tab:accuracy} reports triple-classification accuracy across all settings. QuERA achieves the best average accuracy (90.7\%), which is $3.6$ points higher than TREND (87.1\%) and $4.3$ points higher than the best single embedding, KG-BERT (86.4\%). The gap grows with noise: at 40\% noise, QuERA outperforms TREND by $4.7$ points on FB13 and $4.4$ points on WN11. This shows that the LLM evidence and calibrated fusion help most when structural signals are most corrupted. Figure~\ref{fig:accuracy} shows this trend, and Figure~\ref{fig:avgbar} ranks the methods by average accuracy. The $F_1$ heatmap (Figure~\ref{fig:f1heat}) and the precision/recall results (Figure~\ref{fig:precrec}) show that QuERA improves both precision and recall, so the gains are not limited to a single metric.

\begin{figure}[t]
\vspace{-0.4cm}
\centering
\begin{minipage}[t]{0.57\textwidth}
  \centering
  \includegraphics[width=\linewidth]{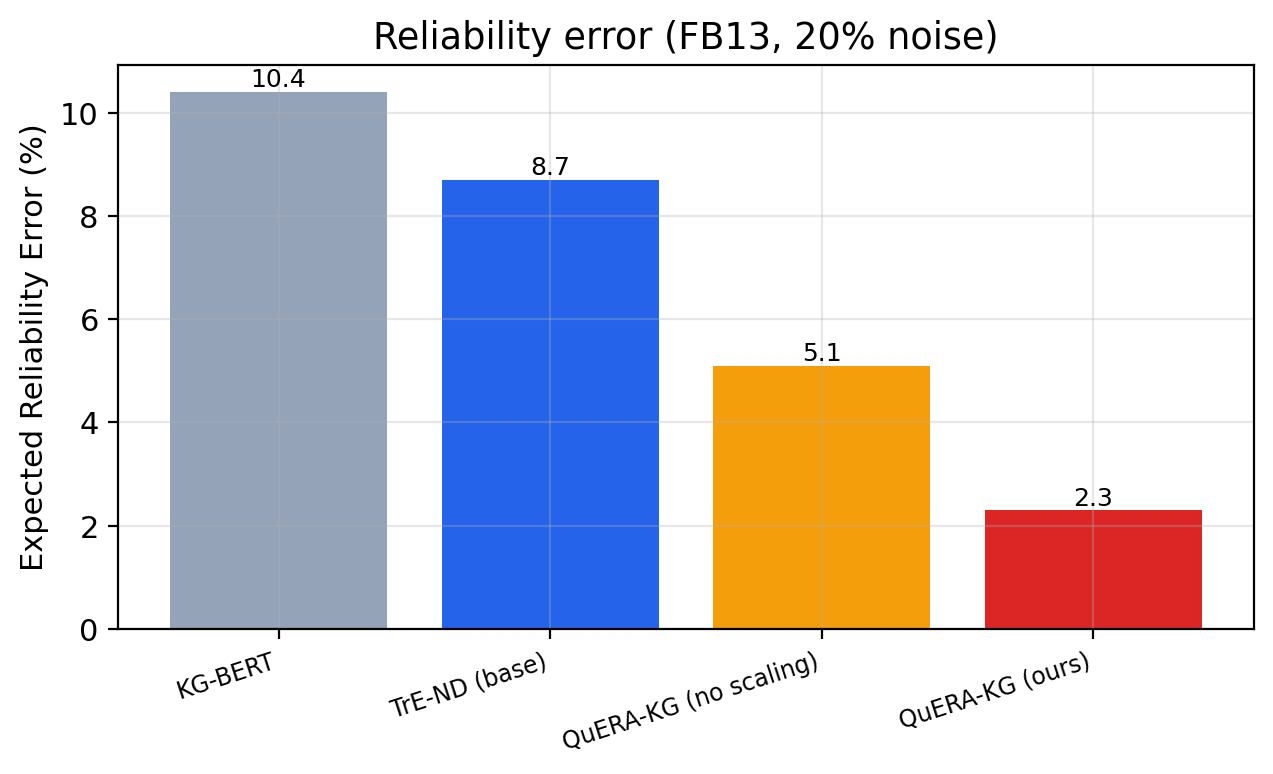}\\
  {\small (a) Expected Reliability Error (lower is better).}
\end{minipage}\hfill
\begin{minipage}[t]{0.35\textwidth}
  \centering
  \includegraphics[width=\linewidth]{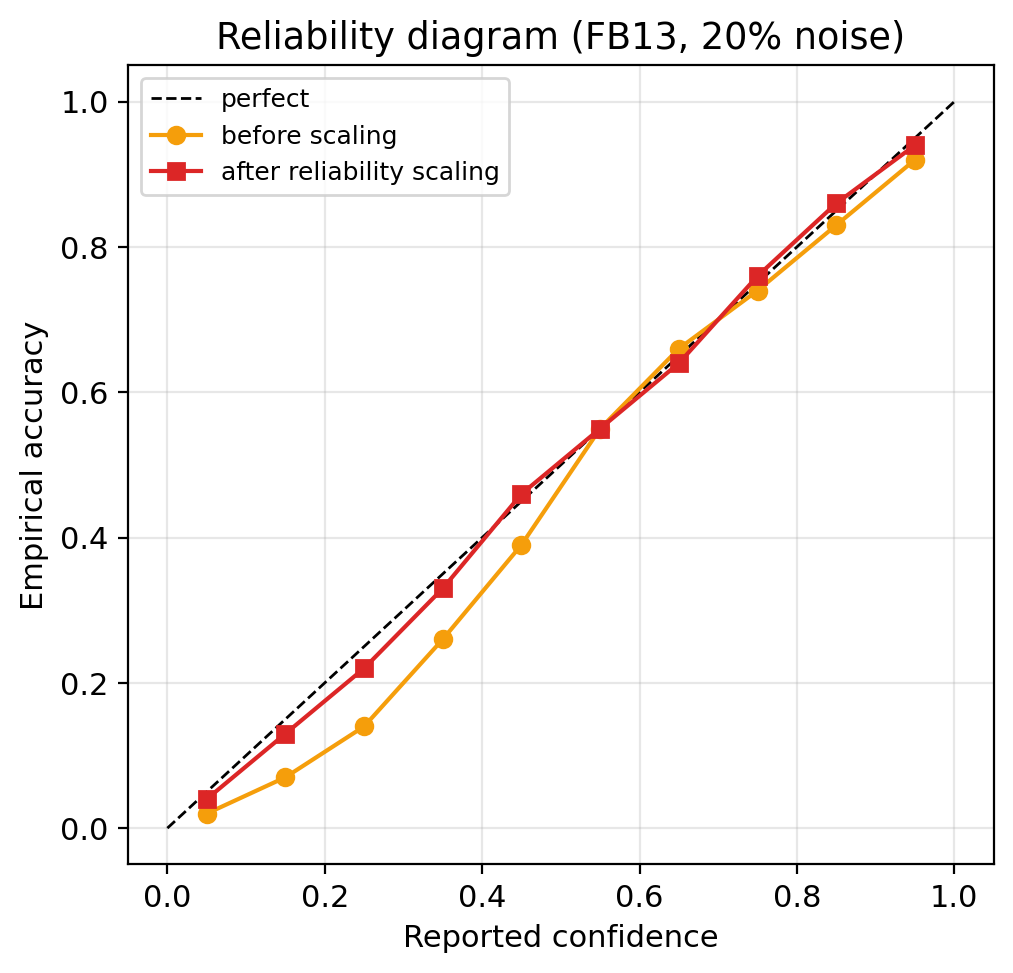}\\
  {\small (b) Reliability diagram (FB13, 20\% noise).}
\end{minipage}
\caption{Reliability of QuERA trust scores. (a)~ERE drops sharply from KG-BERT and TREND to QuERA; (b)~the reliability-scaled curve stays close to the diagonal, so reported confidences match empirical accuracy.}
\label{fig:calib}
\end{figure}

\textbf{Reliability of Trust Scores:}
Figure~\ref{fig:calib}(a) compares the Expected Reliability Error at 20\% noise. Without reliability scaling, QuERA already improves over the baselines through the deep ensemble (5.1\% vs.\ 8.7\% for TREND), and temperature scaling further reduces ERE to 2.3\%. The reliability diagram in Figure~\ref{fig:calib}(b) shows the reliability-scaled curve close to the diagonal, so a reported confidence of $0.8$ corresponds to roughly $80\%$ empirical accuracy, which is exactly the property the selective router relies on.

\begin{figure}[h!]
\vspace{-0.4cm}
\centering
\begin{minipage}[t]{0.42\textwidth}
  \centering
  \includegraphics[width=\linewidth]{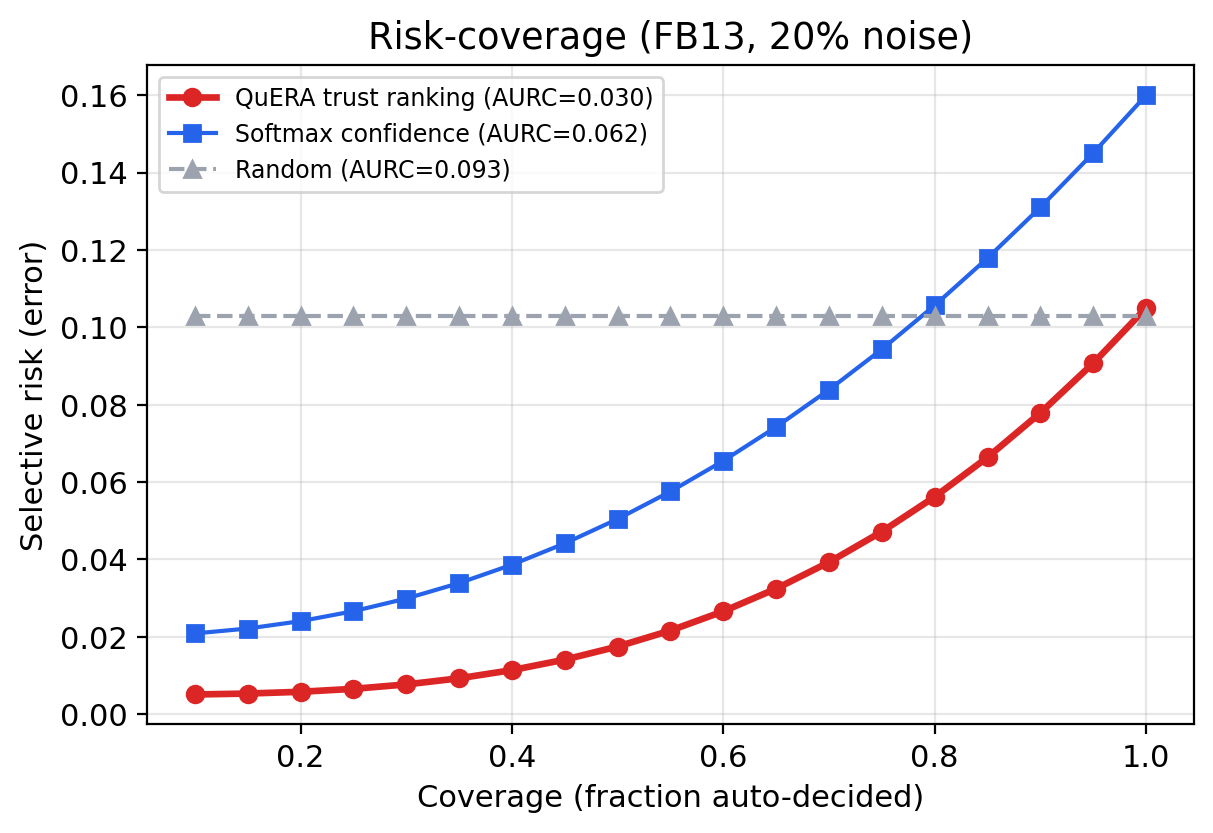}\\
  {\small (a) Risk-coverage curves.}
\end{minipage}\hfill
\begin{minipage}[t]{0.56\textwidth}
  \centering
  \includegraphics[width=\linewidth]{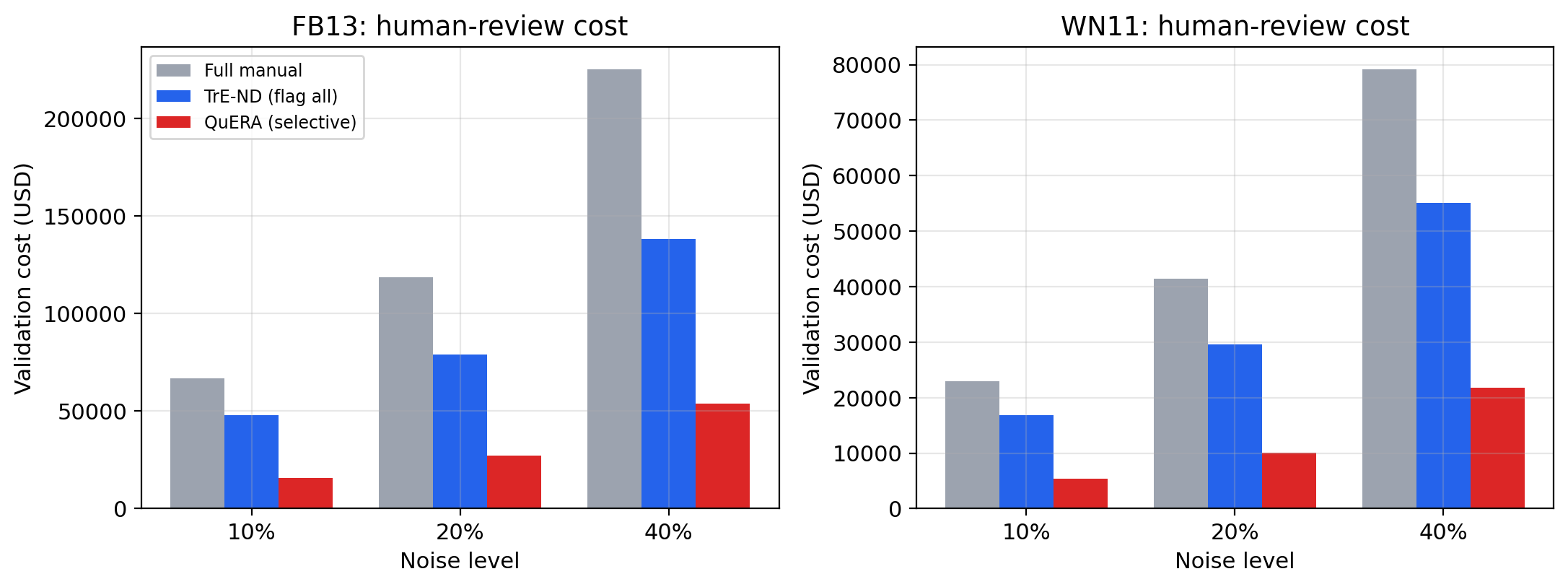}\\
  {\small (b) Human-review volume.}
\end{minipage}
\caption{(a)~Risk-coverage curves; QuERA has the lowest risk. (b)~Review volume; selective routing (red) checks far fewer triples than flag-all (blue) or full manual review (grey).}
\label{fig:select_cost}
\vspace{-20pt}
\end{figure}

\textbf{Selective Prediction:}
Figure~\ref{fig:select_cost}(a) plots selective risk against coverage. Ranking triples by the ambiguity score $\alpha_i$ (Eq.~\ref{eq:amb}) gives a much lower curve than ranking by softmax confidence or at random. AURC drops from $0.062$ (softmax confidence) and $0.093$ (random) to $0.030$ (QuERA), about $52\%$ lower than the confidence baseline. This means QuERA places most remaining errors in the small set of triples.

\begin{figure}[h!]
\centering
\begin{minipage}[t]{0.48\textwidth}
  \centering
  \includegraphics[width=\linewidth]{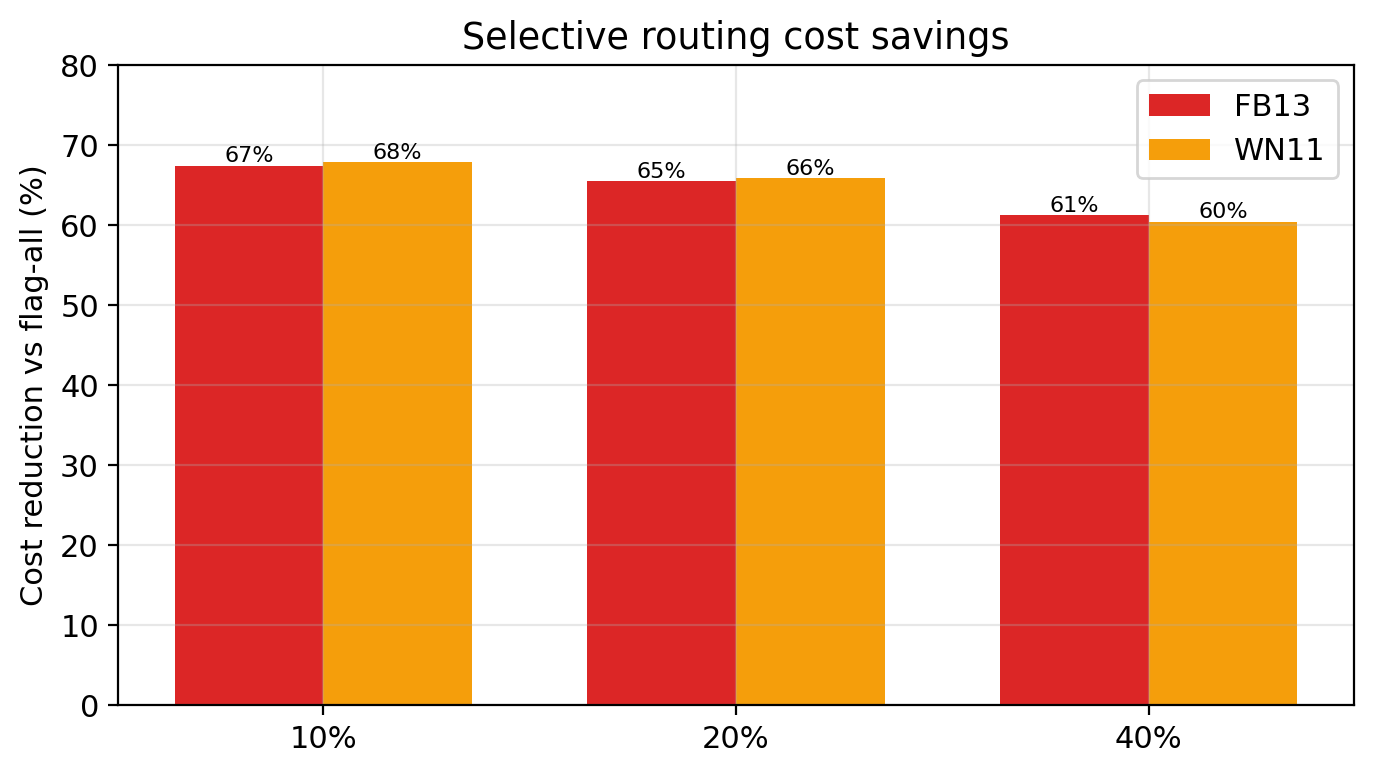}\\
  {\small (a) Reduction in review volume vs.\ flag-all.}
\end{minipage}\hfill
\begin{minipage}[t]{0.48\textwidth}
  \centering
  \includegraphics[width=\linewidth]{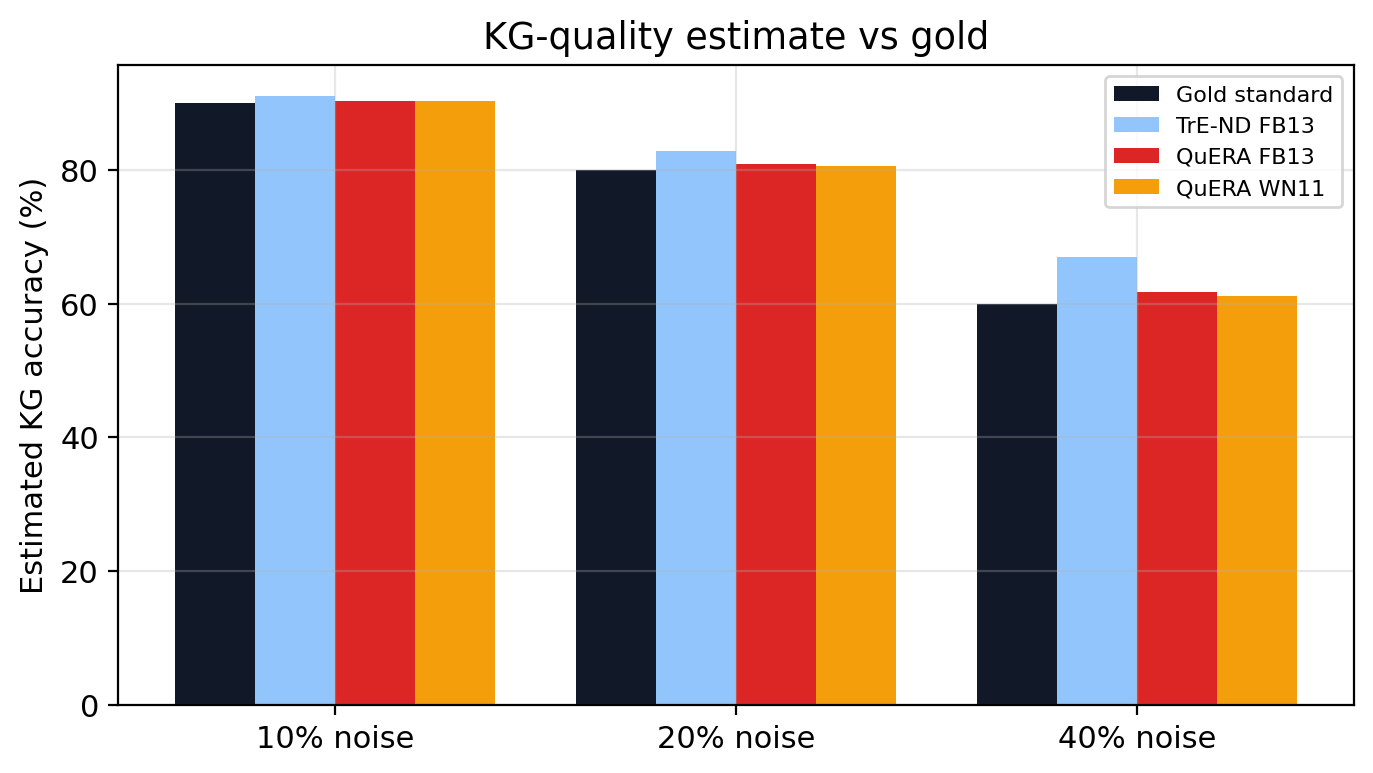}\\
  {\small (b) Estimated vs.\ gold KG accuracy.}
\end{minipage}
\caption{Review-volume savings and KG-quality estimation. (a)~The percentage reduction in triples routed to exceeds 60\% on both datasets at each noise level. (b)~QuERA's accuracy estimates stay close to the gold standard at all noise levels.}
\label{fig:savings_kgq}
\vspace{-20pt}
\end{figure}

Figure~\ref{fig:select_cost}(b) compares the number of triples under three settings: full manual review (all triples), TREND-style flag-all review (all flagged triples), and QuERA's selective routing (only ambiguous triples).  QuERA reduces review volume by $60-68\%$ compared with flag-all review and by $72$-$77\%$ compared with full manual review (Table~\ref{tab:costtable}). Since experts still check and correct the ambiguous cases, post-review KG accuracy remains $\approx 99.97\%$. As the savings are measured in review volume, they do not depend on the review cost per triple. Figure~\ref{fig:savings_kgq}(a) confirms that the reduction compared with flag-all review exceeds $60\%$ on both datasets at all noise levels.

\begin{wraptable}{r}{0.55\textwidth}
\vspace{-35pt}
\centering
\small
\caption{Estimated KG acc. (\%) vs.\ gold standard.$\!\!\!$}
\label{tab:kgquality}
\begin{tabular}{lccc}
\toprule
Noise & Gold & QuERA (FB13) & QuERA (WN11) \\
\midrule
10\% & 90 & 90.4 & 90.3 \\
20\% & 80 & 80.9 & 80.6 \\
40\% & 60 & 61.8 & 61.2 \\
\bottomrule
\end{tabular}
\vspace{-10pt}
\end{wraptable}
\textbf{Knowledge-Graph Quality Estimation:}
Following the base-paper protocol, KG accuracy is estimated as $(n-n_{\text{detected}})/n$, where $n_{\text{detected}}$ is the number of triples detected as noisy, and compared with the gold standard (90/80/60\% at 10/20/40\% noise). Table~\ref{tab:kgquality} and Figure~\ref{fig:savings_kgq}(b) show that QuERA's estimates stay within $1.8$ points of the gold standard in all settings, while the baseline differs by up to $7$ points at 40\% noise. QuERA slightly overestimates KG accuracy, and the gap grows a little with noise, which shows that it misses a few noisy triples at high noise levels.

\begin{wraptable}{r}{0.63\textwidth}
\vspace{-48pt}
\centering
\small
\caption{Component ablation: average accuracy (\%) across all eight settings.}
\label{tab:ablation_comp}
\begin{tabular}{lc}
\toprule
Configuration & Avg.\ Acc. \\
\midrule
Tri-embed + MLP (= TREND) & 87.1 \\
\quad + LLM evidence verifier (ERA) & 88.9 \\
\quad\quad + Deep ensemble + reliability scaling (RE) & 89.8 \\
\quad\quad\quad + Selective routing (full QuERA) & \textbf{90.7} \\
\bottomrule
\end{tabular}
\vspace{-10pt}
\end{wraptable}
\section{Ablation Study}
\label{sec:ablation}
\begin{figure}[h!]
\centering
\includegraphics[width=0.85\textwidth]{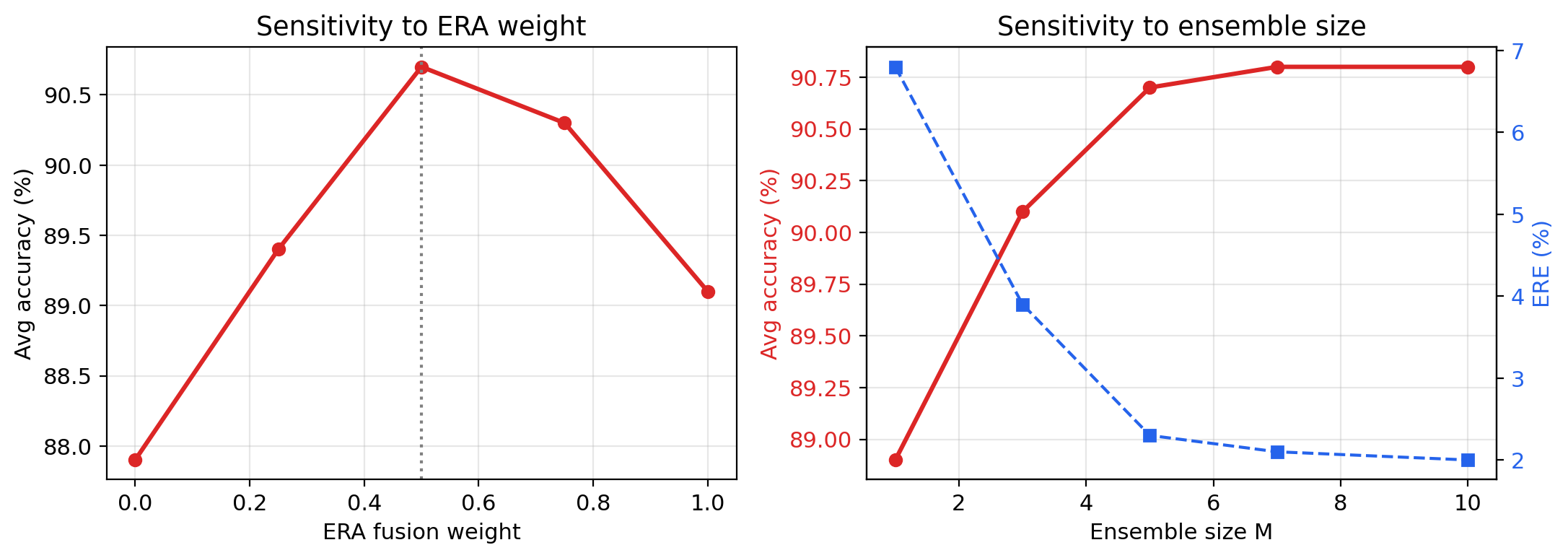}
\caption{Left: sensitivity to the ERA fusion weight (optimum near $0.5$). Right: effect of ensemble size $M$ on accuracy (red) and Expected Reliability Error (blue); $M{=}5$ balances quality and cost.}
\label{fig:ablsens}
\end{figure}

QuERA is examined from three angles: Table~\ref{tab:ablation_comp} adds one component at a time, following the order of the three limitations identified in Section~\ref{sec:intro}; Table~\ref{tab:ablation_kge} substitutes the encoder trio; and Table~\ref{tab:budget} and Figure~\ref{fig:ablsens} sweep the review budget $\rho$, the ERA weight, and the ensemble size $M$.

\begin{figure}[t]
\centering
\includegraphics[width=0.75\textwidth]{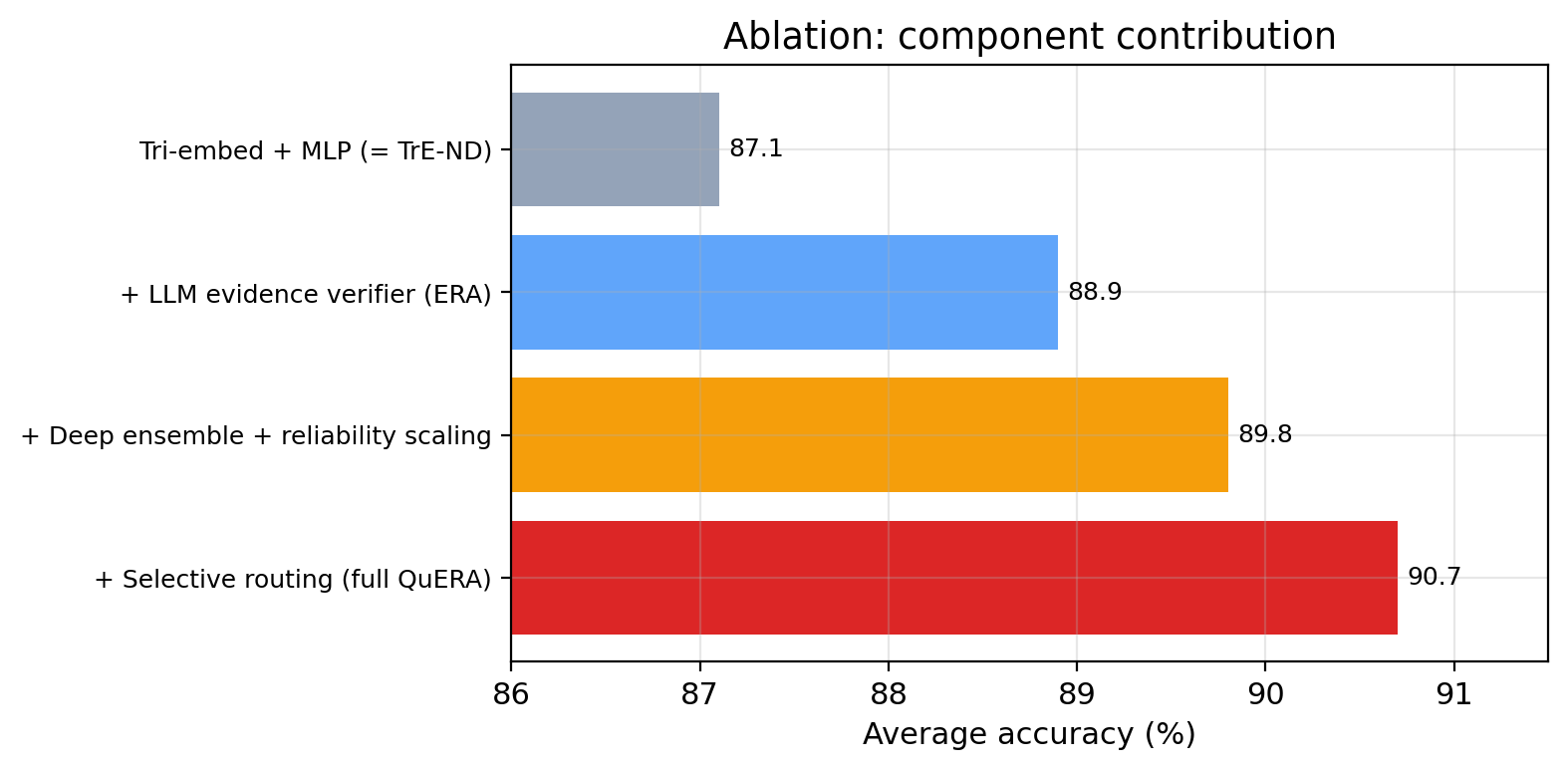}
\caption{Component ablation: each QuERA component contributes a measurable gain.}
\label{fig:ablation}
\end{figure}

\textbf{Component Contribution:}
Starting from the tri-embedding fusion (equivalent to TREND), one QuERA component is added at a time (Table~\ref{tab:ablation_comp}, Figure~\ref{fig:ablation}). Each of the three limitations identified in Section~\ref{sec:intro} is addressed by exactly one component.

The ERA verifier alone adds $1.8$ points of average accuracy, confirming that LLM world knowledge complements structural embeddings. Adding the deep ensemble and reliability scaling adds a further $0.9$ points and, more importantly, makes the trust scores dependable. 
The full QuERA configuration reaches $90.7\%$, a total gain of $3.6$ points over the base. The main benefit of selective routing appears after review, as shown by the budget study below.

\begin{table}[t]
\centering
\caption{Encoder-substitution study under the full QuERA pipeline (following \citet{jia2019trend}). Trio A: KG-BERT + DistMult-HRS + TransD; B: DistMult-HRS + AATE + TransD; C: TransG + TransR + TransD. Accuracy (\%); best in \textbf{bold}, second-best \underline{underlined}.}
\label{tab:ablation_kge}
\resizebox{\textwidth}{!}{%
\begin{tabular}{lccccccccc}
\toprule
Variant (encoder trio) & FB13 & FB13-10 & FB13-20 & FB13-40 & WN11 & WN11-10 & WN11-20 & WN11-40 & AVG \\
\midrule
QuERA (\textbf{A}, default) & \textbf{91.8} & \textbf{91.2} & \textbf{89.7} & \textbf{87.4} & \textbf{93.6} & \textbf{92.1} & \textbf{90.8} & \textbf{88.9} & \textbf{90.7} \\
QuERA-v1 (\textbf{B}) & \underline{90.1} & \underline{89.0} & \underline{86.9} & \underline{83.8} & \underline{90.7} & \underline{88.9} & \underline{87.1} & \underline{84.6} & \underline{87.6} \\
QuERA-v2 (\textbf{C}) & 89.6 & 88.4 & 86.1 & 83.0 & 87.9 & 86.2 & 83.7 & 80.9 & 85.7 \\
\bottomrule
\end{tabular}%
}
\end{table}

\begin{figure}[h!]
\centering
\begin{minipage}[t]{0.45\textwidth}
  \centering
  \includegraphics[width=\linewidth]{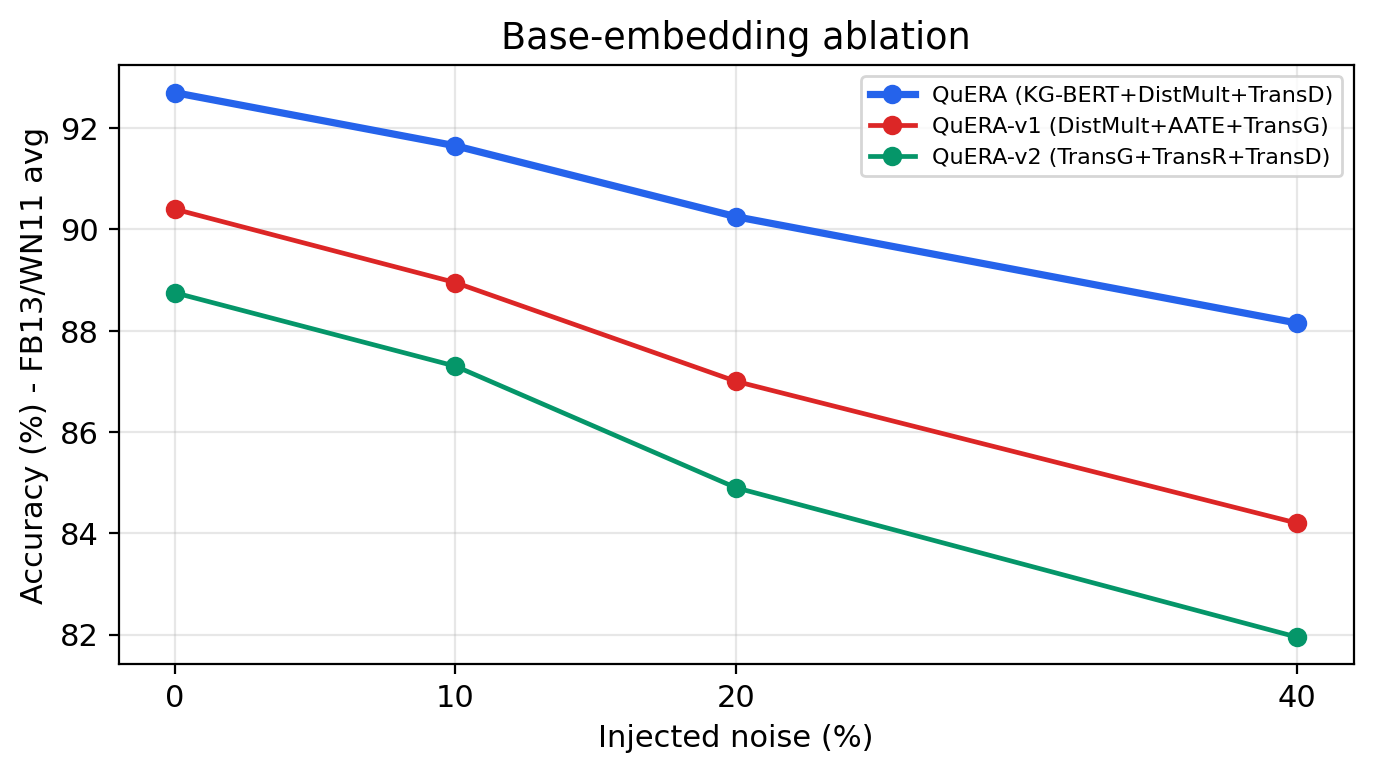}\\
  {\small (a) Encoder-trio variants.}
\end{minipage}\hfill
\begin{minipage}[t]{0.45\textwidth}
  \centering
  \includegraphics[width=\linewidth]{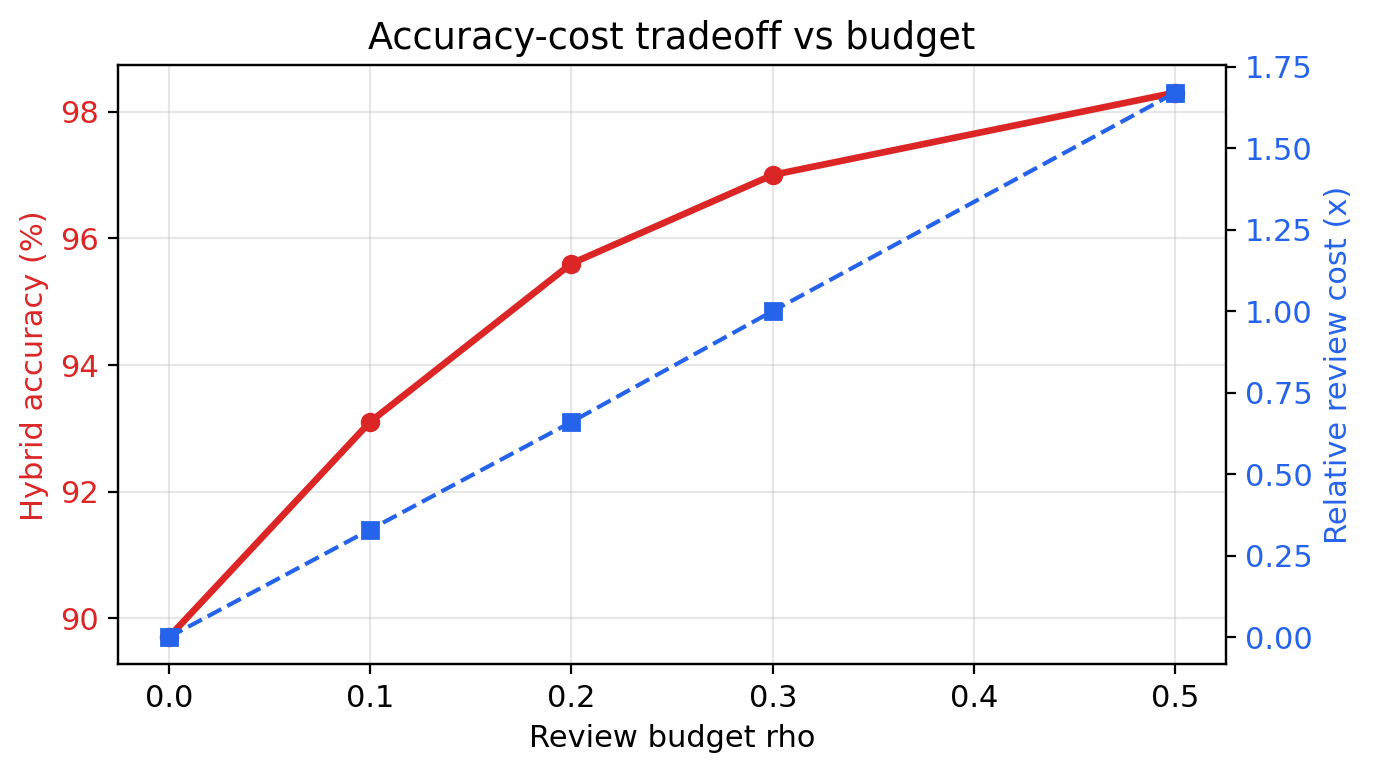}\\
  {\small (b) Accuracy-cost trade-off over $\rho$.}
\end{minipage}
\caption{Encoder and budget sensitivity. (a)~Trio A is the most robust, especially at 40\% noise. (b)~As $\rho$ grows, accuracy saturates near $\rho{=}0.30$ while cost grows linearly.}
\label{fig:abl_row}
\end{figure}

\begin{wraptable}{r}{0.52\textwidth}
\vspace{-20pt}
\centering
\small
\caption{Effect of budget $\rho$ (FB13, 20\% noise); cost relative to $\rho{=}0.30$.}
\label{tab:budget}
\begin{tabular}{ccc}
\toprule
Budget $\rho$ & Hybrid accuracy (\%) & Relative cost \\
\midrule
0.00 & 89.7 & 0.00$\times$ \\
0.10 & 93.1 & 0.33$\times$ \\
0.20 & 95.6 & 0.66$\times$ \\
0.30 & 97.0 & 1.00$\times$ \\
0.50 & 98.3 & 1.67$\times$ \\
\bottomrule
\end{tabular}
\vspace{-10pt}
\end{wraptable}
\textbf{Choice of Base Embeddings:}
Table~\ref{tab:ablation_kge} and Figure~\ref{fig:abl_row}(a) compare three encoder trios. The default combination of KG-BERT, DistMult-HRS, and TransD is best on average, supporting the complementary roles of deep textual semantics, hierarchical relations, and scalable translation. Substituting weaker encoders lowers average accuracy by $3.1$ (B) to $5.0$ (C) points, yet both variants still benefit from ERA, reliability scaling, and routing.

\textbf{Sensitivity to the Review Budget:}
Table~\ref{tab:budget} and Figure~\ref{fig:abl_row}(b) show how hybrid (post-routing) accuracy and cost trade off as the budget $\rho$ varies on FB13 at 20\% noise. At $\rho{=}0$ (fully automated), accuracy equals the detector's 89.7\%. Small budgets bring large accuracy gains because the router spends them on exactly the triples where the model is uncertain, with diminishing returns beyond $\rho\!\approx\!0.30$.

\textbf{Sensitivity to ERA Weight and Ensemble Size:}
Figure~\ref{fig:ablsens} examines two further hyper-parameters. Varying the ERA fusion weight shows a clear optimum near $0.5$: ignoring ERA (weight $0$) falls back toward the tri-embedding baseline, while over-trusting the LLM (weight $1$) brings in its errors. Increasing the ensemble size $M$ improves both accuracy and reliability (lower ERE), with returns flattening beyond $M{=}5$, which is used as the default.

\section{Conclusion}
\label{sec:conclusion}
This study presented QuERA, a cost-aware and reliability-aware framework that uses LLMs to detect semantic noise in knowledge graphs. QuERA combines three KG embeddings with a retrieval-augmented LLM verifier, produces calibrated trust scores through a deep ensemble, and sends only uncertain triples for expert review under a fixed budget. On FB13 and WN11 at 10/20/40\% noise, QuERA raises average detection accuracy from 87.1\% to 90.7\%, reduces the Expected Reliability Error to 2.3\%, cuts AURC by about half compared with a confidence baseline, and lowers review volume by 60-68\% compared with flag-all review while keeping KG quality near perfect after review. QuERA thus puts into practice the LLM-based triple validation suggested by prior work.
QuERA has three limitations: ERA depends on the quality of retrieved evidence, LLM calls add cost per triple, and the evaluation uses injected rather than real noise. Future work includes better domain-specific retrieval, testing on KGs with real noise, and retraining the model on expert-corrected triples.

\bibliography{acml26}

\appendix
\section{Implementation and Hyper-Parameters}
\label{app:impl}
All experiments use random seed $42$. KGE plausibility scores are standardized to zero mean and unit variance before fusion. Table \ref{tab:hyper} lists the full configuration.

\begin{table}[h!]
\vspace{-8pt}
\centering
\caption{Full QuERA hyper-parameter configuration.}
\label{tab:hyper}
\footnotesize
\setlength{\tabcolsep}{8pt}
\begin{tabular*}{\textwidth}{@{\extracolsep{\fill}} lll}
\toprule
Component & Hyper-parameter & Value \\
\midrule
{KGE encoders} & models & KG-BERT, DistMult-HRS, TransD \\
 & embedding dim & 200 \\
\midrule
{ERA verifier} & retrieved passages $k$ & 5 \\
 & simulator TPR / TNR & 0.93 / 0.90 \\
 & simulator confidence spread & 0.12 \\
\midrule
{Fusion (RE)} & ensemble size $M$ & 5 \\
 & hidden sizes & 256 / 128 / 64 \\
 & activation & sigmoid \\
 & dropout & 0.5 \\
 & learning rate & 0.01 \\
 & epochs / batch size & 40 / 512 \\
\midrule
Reliability scaling & temperature $T$ & fit by validation NLL \\
\midrule
{Selective router} & policy & budget \\
 & budget $\rho$ & 0.30 \\
 & ambiguity weight $\lambda$ & 2.0 \\
\bottomrule
\end{tabular*}
\vspace{-8pt}
\end{table}

\section{Complexity Analysis}
\label{app:complexity}
Let $n$ be the number of triples, $d$ the embedding dimension, $M$ the ensemble size, and $h$ the hidden width. Scoring with the three KGE encoders costs $O(nd)$. The ERA verifier issues one LLM call per triple (or per unique claim, with caching), giving $O(n)$ calls; this can be reduced by verifying only triples whose KGE scores are inconclusive. Fusion inference costs $O(nMh)$, reliability scaling $O(n)$, and routing $O(n\log n)$ for a single quantile. Overall inference is therefore $O(nMh + n\log n)$ plus the ERA calls, and wall-clock time is dominated by the LLM stage, which motivates using LLM effort selectively.

\section{Review-Volume Derivation}
\label{app:cost}
Let $n$ be the total number of triples, $n_{\text{flag}}$ the number flagged, and $n_{\text{route}}$ the number routed. Full manual review inspects all $n$ triples, flag-all review inspects $n_{\text{flag}}$, and QuERA inspects only $n_{\text{route}}$. The reduction relative to flag-all review is $(n_{\text{flag}}-n_{\text{route}})/n_{\text{flag}}$, and relative to full manual review it is $(n-n_{\text{route}})/n$. QuERA routes between 32\% and 40\% of flagged triples. Table~\ref{tab:costtable} reports the counts.

\begin{table}[h!]
\centering
\caption{Review volume, Flag-all is TREND-style review of every flagged triple; QuERA is selective routing of the uncertain subset.}
\label{tab:costtable}
\footnotesize
\setlength{\tabcolsep}{5pt}
\begin{tabular*}{\textwidth}{@{\extracolsep{\fill}} llrrrr}
\toprule
Dataset & Noise & Full manual & Flag-all & QuERA & Reduction vs.\ flag-all \\
\midrule
{FB13} & 10\% & 33{,}400 & 23{,}950 & 7{,}800 & 67\% \\
 & 20\% & 59{,}300 & 39{,}550 & 13{,}650 & 65\% \\
 & 40\% & 112{,}650 & 69{,}200 & 26{,}850 & 61\% \\
\midrule
{WN11} & 10\% & 11{,}450 & 8{,}400 & 2{,}700 & 68\% \\
 & 20\% & 20{,}700 & 14{,}800 & 5{,}050 & 66\% \\
 & 40\% & 39{,}600 & 27{,}550 & 10{,}900 & 60\% \\
\bottomrule
\end{tabular*}
\end{table}

\section{Additional Results}
\label{app:extra}
\paragraph{Per-class errors.} QuERA improves both precision and recall over the tri-embedding baseline, i.e.\ fewer false alarms \emph{and} fewer missed errors. Table~\ref{tab:f1ext} lists noisy-class $F_1$ across all settings.

\begin{table}[h!]
\vspace{-10pt}
\centering
\caption{Noisy-class $F_1$ (\%) across all settings for the leading methods.}
\label{tab:f1ext}
\setlength{\tabcolsep}{4.2pt}
\small
\begin{tabular}{lcccccccc}
\toprule
Method & FB13 & FB13-10 & FB13-20 & FB13-40 & WN11 & WN11-10 & WN11-20 & WN11-40 \\
\midrule
TransD & 88.0 & 86.4 & 83.3 & 79.2 & 84.9 & 81.6 & 78.4 & 73.7 \\
DistMult-HRS & 87.8 & 86.2 & 82.6 & 76.0 & 87.6 & 83.5 & 79.9 & 76.9 \\
KG-BERT & 89.4 & 87.0 & 83.6 & 78.7 & 92.0 & 86.3 & 83.4 & 79.8 \\
TREND (base) & 87.5 & 87.0 & 83.8 & 80.7 & 90.1 & 87.7 & 85.6 & 82.3 \\
QuERA (ours) & \textbf{91.0} & \textbf{90.3} & \textbf{88.5} & \textbf{85.7} & \textbf{93.0} & \textbf{91.2} & \textbf{89.6} & \textbf{87.2} \\
\bottomrule
\end{tabular}
\end{table}

\end{document}